\documentclass[letterpaper]{article} % DO NOT CHANGE THIS
\usepackage{aaai2027}  % DO NOT CHANGE THIS
\usepackage[hyphens]{url}  % DO NOT CHANGE THIS
\usepackage{graphicx} % DO NOT CHANGE THIS
\usepackage{natbib}  % DO NOT CHANGE THIS AND DO NOT ADD ANY OPTIONS TO IT
\usepackage{caption} % DO NOT CHANGE THIS AND DO NOT ADD ANY OPTIONS TO IT
\usepackage{algorithm}
\usepackage{algorithmic}

\usepackage{newfloat}
\usepackage{listings}
\DeclareCaptionStyle{ruled}{labelfont=normalfont,labelsep=colon,strut=off} % DO NOT CHANGE THIS
\floatstyle{ruled}
\newfloat{listing}{tb}{lst}{}
\floatname{listing}{Listing}

\usepackage{booktabs}

\title{STAR: Task-Adaptive Dual-Axis Control for\\
Unified Training-Free Image Editing}

\author{
    Yujeong Seo,
    Kwangsu Kim\corresponding
}

\affiliations{
    Sungkyunkwan University\\
    syj000229@g.skku.edu, kim.kwangsu@skku.edu
}

\begin{document}

\maketitle

\begin{abstract}
Despite the success of training-free image editing, the trade-off between preservation and editability remains a central challenge.  Existing methods rely on static intervention configurations shared
across editing intents, biasing performance toward particular edit
types and making this balance difficult to maintain consistently. Through empirical analysis, we find that Diffusion Transformers (DiTs) handle semantic information---from global layouts to fine-grained textures---distinctly across two axes: denoising steps (Time) and transformer layers (Depth).
This demonstrates that a single intervention strategy that overlooks
such Time--Depth variation is prone to under- or over-editing:
resolving this trade-off therefore requires pinpointing appropriate
coordinates that determine \textit{when} and \textit{where} to intervene. Building on this insight, we propose the Semantic Task-Adaptive Router (STAR), a unified framework for task-adaptive dual-axis control that categorizes user intent and assigns the corresponding Time--Depth coordinates. STAR achieves a superior
preservation--editability balance across diverse editing categories
while producing natural, artifact-free results.
\end{abstract}


\section{Introduction}
\label{sec:intro}

Diffusion Transformers (DiTs)~\cite{peebles2023scalable} have advanced text-to-image generation by scaling self-attention to model global context, improving both visual fidelity and prompt alignment. However, their scale makes fine-tuning~\cite{brooks2023instructpix2pix,zhang2023magicbrush,ruiz2023dreambooth} computationally expensive, motivating training-free
editing~\cite{meng2021sdedit,avrahami2025stable,hertz2022prompt}. Training-free editing, however, remains fundamentally limited by the preservation--editability trade-off: stronger intervention improves compliance with the target instruction but often damages source content, whereas conservative intervention preserves the input at the cost of insufficient editing.

Existing methods typically address this trade-off using intervention
configurations shared across editing requests, such as feature or
attention injection~\cite{tumanyan2023plug,tewel2025add,cao2023masactrl}
and fixed hyperparameters~\cite{couairon2022diffedit,meng2021sdedit}.
Yet different requests impose different requirements: global structural
edits need greater spatial flexibility, whereas localized object-level
edits demand stronger preservation of source identity and layout.
Consequently, a uniform configuration may over-constrain some requests
while under-constraining others.

These distinct requirements motivate our central hypothesis:
balancing preservation and editability requires intent-dependent
operating points in a joint intervention space defined by transformer
\textit{Depth} and denoising \textit{Time}, rather than a single
global control configuration. Depth specifies \emph{where} source
information constrains the model, while Time determines \emph{when}
and for how long it influences the evolving latent trajectory.
Despite their complementary roles in training-free editing, how these
two dimensions should be coordinated across editing intents remains
underexplored.

\begin{figure}[t]
    \centering
    \includegraphics[width=\columnwidth]{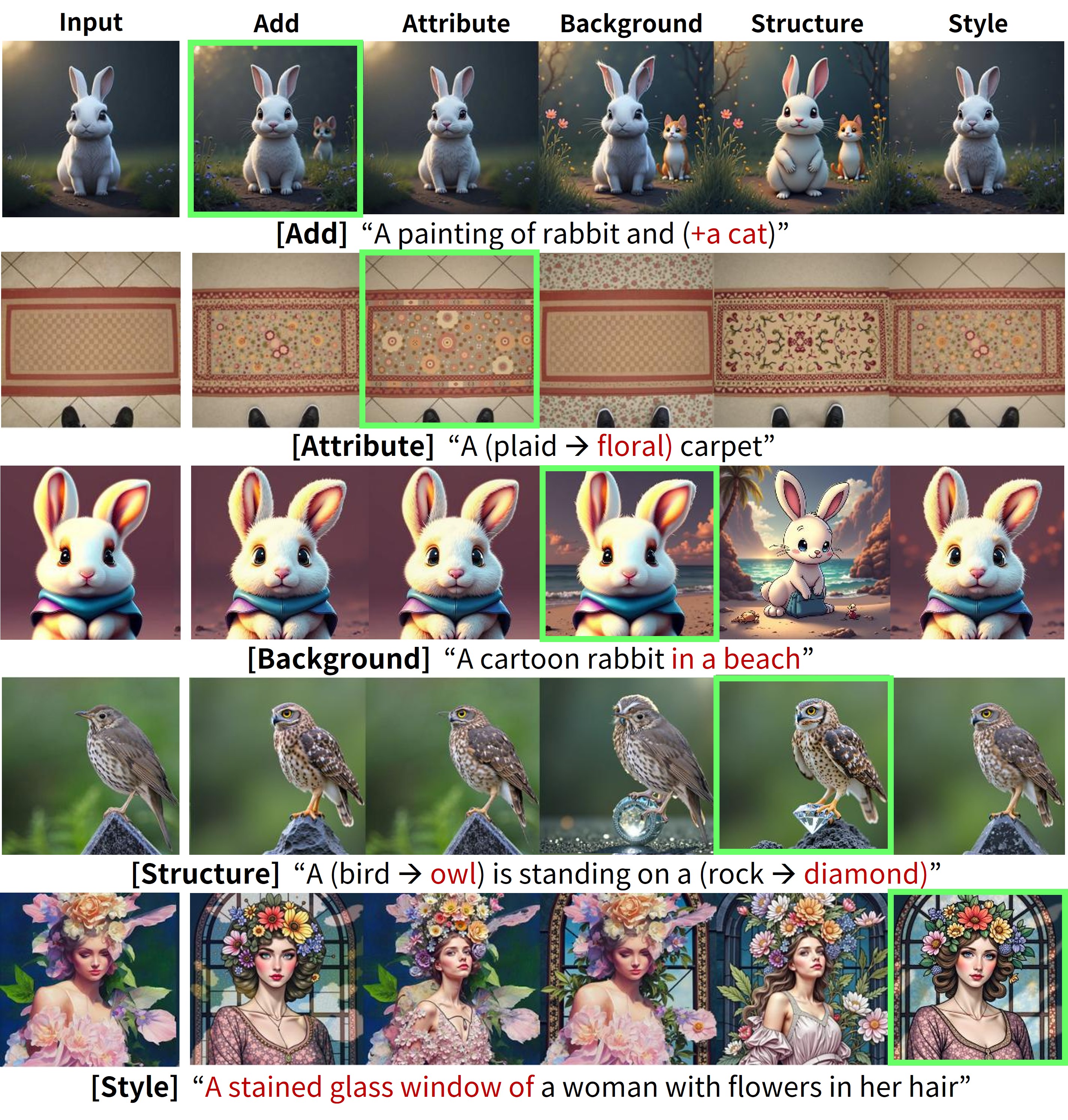}
    \caption{
    Cross-applying the five control profiles to each source–instruction pair yields different editing outcomes. The matched profile (green)
    provides the most favorable preservation--editability balance.
    }
    \label{fig:task_coordinates}
\end{figure}

To test this hypothesis, we organize open-ended editing requests into
five broad categories---\textit{Attribute, Structure, Background,
Style}, and \textit{Add}---following prior benchmarks and
taxonomies~\cite{shuai2024survey,wang2023imagen,ju2024pie}. We then systematically analyze FLUX~\cite{flux2024} along both axes. Its 57
transformer blocks enable depth-wise analysis of intervention
sensitivity, while the denoising trajectory provides the temporal
dimension. Our layer-wise ablations and trajectory analyses reveal task-dependent operating points across the Time--Depth space.
Figure~\ref{fig:task_coordinates} previews this behavior by
cross-applying the five profiles identified through our analysis.
With the source image and target instruction fixed, mismatched profiles
either suppress the requested edit or alter unrelated content, whereas
the matched profile preserves source content while realizing the
requested edit. These results support task-specific intervention
profiles over a single global configuration. 

We therefore introduce the \textbf{Semantic Task-Adaptive Router
(STAR)}, a training-free framework that maps each editing instruction
to an intent-specific Time--Depth control profile. We derive these
profiles from task-wise layer sensitivity distributions and
preservation--editability trade-offs across temporal cutoffs. At inference
time, STAR routes each request to the corresponding profile, while an
example-dependent strength further modulates the target--source balance.
By coordinating selective self-attention control along Depth with latent
anchoring along Time, STAR applies these task-specific profiles within a
unified inference-time framework, enabling adaptive control across
diverse editing intents without fine-tuning or model updates.
Our main contributions are summarized as follows:
\begin{itemize}
    \item We present a systematic dual-axis analysis of semantic control
in DiTs, revealing that different editing intents favor distinct
functional profiles over transformer-layer subsets and denoising
regimes.
    \item We introduce STAR, a training-free framework that adaptively coordinates complementary Depth- and Time-axis interventions through task-specific control profiles.
    \item Extensive experiments demonstrate that STAR improves the preservation--editability balance over existing training-free approaches and generalizes across diverse U-Net- and DiT-based backbones as well as editing frameworks, without retraining.
\end{itemize}

\begin{figure*}[t]
\centering
\includegraphics[width=0.75\textwidth]
{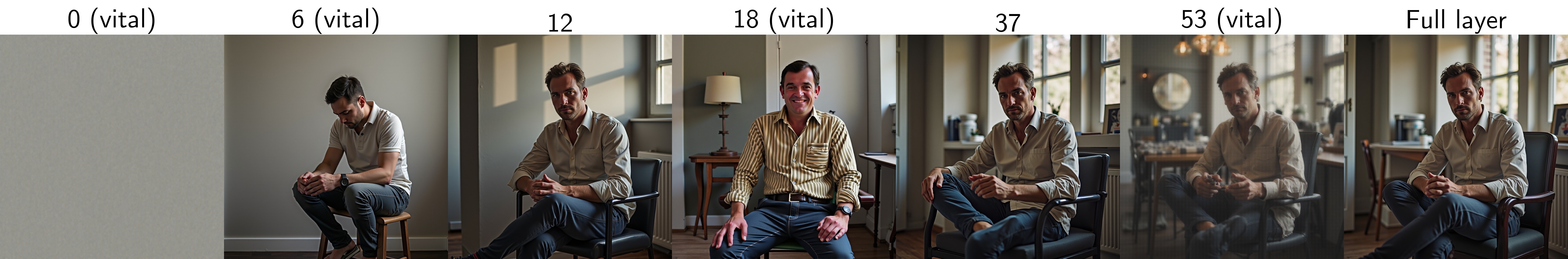}
\caption{
Single-layer ablation on a representative \textit{Structure} edit.
Vital layers are indicated in the labels, and the full-layer output without ablation is
shown for reference.
}
\label{fig:ablation_visual}
\end{figure*}

\section{Related Work}
\label{sec:related_work}
\subsubsection{Diffusion Transformers (DiTs)}
Recent large-scale text-to-image models~\cite{esser2024scaling,flux2024}
have increasingly shifted from U-Net~\cite{ronneberger2015unet}
backbones to Diffusion Transformers
(DiTs)~\cite{peebles2023scalable}. Whereas U-Nets rely on convolutional
downsampling and upsampling, DiTs process image patches with global
self-attention, enabling effective modeling of long-range semantic
dependencies. FLUX~\cite{flux2024} combines scalable transformer blocks
with Flow Matching and employs a two-stage architecture consisting
of double-stream blocks for separate image and text processing followed
by single-stream blocks over concatenated tokens. Such depth-wise
heterogeneity motivates examining whether different transformer blocks
play distinct roles during image editing.

\subsubsection{Training-Free Image Editing}
Training-free image editing modifies inversion or sampling without
updating model parameters~\cite{meng2021sdedit,couairon2022diffedit}.
Existing methods intervene through latent or noise
trajectories~\cite{meng2021sdedit,couairon2022diffedit},
intermediate features~\cite{tumanyan2023plug}, or attention
mechanisms~\cite{hertz2022prompt,cao2023masactrl,tewel2025add} to
balance prompt alignment and source preservation.

Latent-space approaches range from perturbing the source noise
trajectory~\cite{meng2021sdedit} to blending source and target
latents~\cite{tewel2025add}, while attention-based methods provide
finer structural control. For example,
MasaCtrl~\cite{cao2023masactrl} retrieves correlated source content and
texture through mutual self-attention. Stable Flow~\cite{avrahami2025stable} extends feature injection to DiTs by
identifying a fixed subset of ``vital layers.'' However, whether a
single layer set remains effective across diverse editing requests is
unclear. 

Likewise, prior work has shown that earlier denoising stages
strongly influence global structure, whereas later stages refine
appearance~\cite{hertz2022prompt,balaji2022ediff}. Yet temporal
intervention is still governed by fixed or shared schedules
across editing intents. Such task-agnostic configurations may be suboptimal when
different edits require different degrees of structural flexibility and
source preservation, highlighting the need for task-adaptive control.

\subsubsection{Image Inversion for Real Image Editing}
Text-driven editing of real images typically begins with inversion,
which maps a source image to a latent trajectory that enables faithful
reconstruction. DDIM Inversion~\cite{song2020denoising} reverses the
deterministic DDIM sampling process to obtain a latent noise trajectory,
while Null-Text Inversion~\cite{mokady2023null} further optimizes
unconditional embeddings along this trajectory to improve reconstruction
fidelity. Nevertheless, discretized inversion can accumulate
approximation errors across timesteps and degrade reconstruction.

Flow-based formulations~\cite{liu2022flow,lipman2022flow} instead
describe generation as continuous-time ordinary differential equation
(ODE) transport, providing a
natural basis for inversion in flow-matching models. STAR builds on
Flow-Matching Inversion and introduces task-adaptive interventions over
transformer layers and the denoising trajectory.

\section{Analysis}
\label{sec:analysis}
To design a robust unified editing framework, we analyze the internal semantic representations across the 57 transformer blocks of FLUX.1-dev~\cite{flux2024}. Using a set of 500 diverse prompts, we decompose the intervention space along two dimensions: spatial depth (Where to inject) and the temporal denoising trajectory (When to inject).

\subsection{Depth Axis: Task-Specific Vital Layers}
\label{subsec:depth_analysis}
Recent work~\cite{avrahami2025stable} controls FLUX by injecting
attention features into a fixed subset of ``vital layers''. However,
such task-agnostic layer selection is not uniformly effective across
editing categories with different structural and semantic requirements.
Moreover, relying solely on DINOv2~\cite{oquab2023dinov2} may
overemphasize global semantic changes while overlooking perceptual
and low-level structural effects. We therefore characterize layer
sensitivity using three complementary metrics: DINOv2 feature distance
for semantic variation, LPIPS~\cite{zhang2018lpips} for
perceptual differences, and SSIM~\cite{wang2004ssim} for local
structural variation. Because Depth control transfers source self-attention information, these signals provide a more comprehensive measure of layer sensitivity.

For each task $t$, we measure layer sensitivity by bypassing each
transformer layer $\ell$ and computing the deviation between the full-model output $M_{\mathrm{full}}$ and the ablated output $M_{-\ell}$ over task-aligned prompts $\mathcal{P}_t$.
Because the three metrics operate on different
numerical scales, their layer-wise deviations are z-score normalized
and equally averaged. The resulting task-specific sensitivity score is
\begin{equation}
\begin{array}{rcl}
\bar{D}_m(t,\ell)
&=&
\mathrm{E}_{p\sim\mathcal{P}_t}
\left[
D_m\!\left(
M_{\mathrm{full}}(p),M_{-\ell}(p)
\right)
\right],
\\[2pt]
S_{\mathrm{task}}(t,\ell)
&=&
\displaystyle
\frac{1}{|\mathcal{M}|}
\sum_{m\in\mathcal{M}}
\mathrm{zscore}_{\ell}
\left(\bar{D}_m(t,\ell)\right).
\end{array}
\label{eq:task_sensitivity}
\end{equation}
where
$\mathcal{M}=\{\mathrm{DINOv2},\mathrm{LPIPS},\mathrm{SSIM}\}$.
Higher scores indicate layers whose removal causes greater output
deviation. We treat this sensitivity as intervention leverage: layers
with greater influence on the generated output provide natural
candidates for task-specific attention control.

\begin{figure}[t]
\centering
\includegraphics[width=\columnwidth]{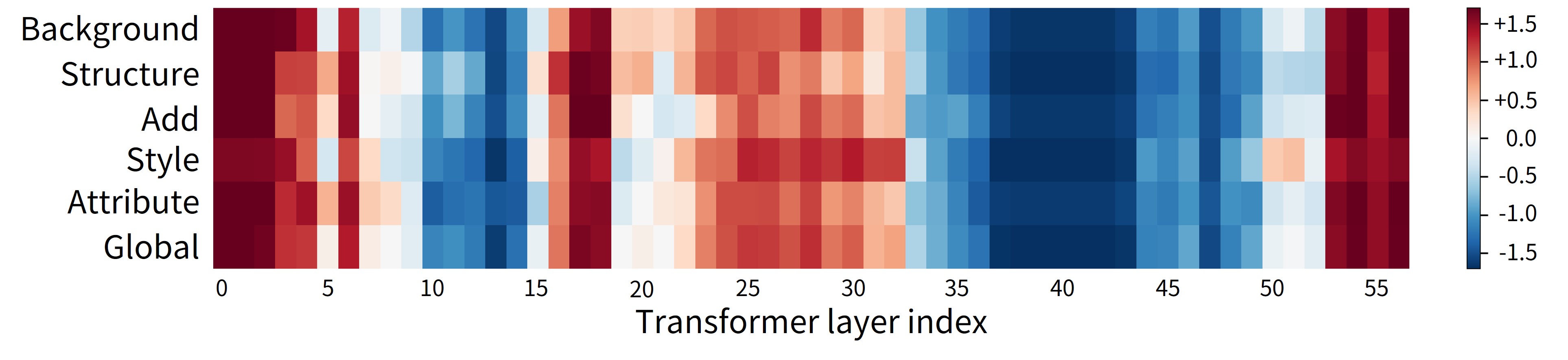}
\caption{
Task-wise distributions of layer sensitivity across transformer depth,
derived from $S_{\mathrm{task}}$.
}
\label{fig:vital_dist}
\end{figure}

As shown in Figure~\ref{fig:vital_dist}, the sensitivity profiles
exhibit category-specific peaks, supporting the task dependence of
effective intervention layers. A shared peak at layer 18 coincides with
the transition between the double- and single-stream stages, while
\textit{Style} exhibits stronger late-layer responses than other
categories. Together with the qualitative ablations
(Figure~\ref{fig:ablation_visual}), these patterns suggest a coarse
depth-dependent tendency: earlier and transition-region layers may
influence content and structure, whereas later layers may relate more
to texture and appearance, although individual layers may support
multiple functions.
% Heatmap Figure

While $S_{\mathrm{task}}$ captures task-sensitive layer importance, its
highest scores may be dominated by universal backbone layers essential
for general synthesis, obscuring more subtle task-specialized effects.
We therefore estimate a global sensitivity baseline
$S_{\mathrm{global}}(\ell)$ from the mean task sensitivity penalized by
cross-task variation, and subtract it to isolate the task-specific
deviation:
\begin{equation}
\Delta_{\mathrm{task}}(t,\ell)
=
S_{\mathrm{task}}(t,\ell)
-
S_{\mathrm{global}}(\ell).
\label{eq:task_residual}
\end{equation}
A larger positive residual indicates that layer $\ell$ is more
sensitive to task $t$ than expected from the shared global pattern.

Rather than selecting a heuristic top-$K$, we determine vital layers
from the sensitivity-score distribution using the Kneedle
algorithm~\cite{satopaa2011knee}. It identifies the point of maximum
curvature, beyond which sensitivity gains become marginal. This yields the global backbone
set $V_{\mathrm{global}}$ from $S_{\mathrm{global}}$, with
$|V_{\mathrm{global}}|=7$. The task-specialized subset
$V_t^{\mathrm{spec}}$ is selected from positive residuals in
$\Delta_{\mathrm{task}}(t,\ell)$, with
$|V_t^{\mathrm{spec}}|\in[2,6]$. We define the final vital-layer set as their
union: $V_t=V_{\mathrm{global}}\cup V_t^{\mathrm{spec}}$.

The resulting selections are robust to both Kneedle sensitivity and
prompt subsampling. The global backbone remains unchanged for
sensitivity values from $0.5$ to $1.5$, while balanced subsamples of
80 prompts per task recover the global and final task-specific sets
with Jaccard similarities~\cite{jaccard1912jaccard} of $0.970$ and
$0.873$, respectively. Additional subsampling and cross-pipeline
analyses are provided in the Supplementary Material.

\subsubsection{Qualitative Validation via Layer Ablation}
Figure~\ref{fig:ablation_visual} provides qualitative support for the
selected layers. Bypassing vital layers 6 and 18 produces pronounced
changes in subject content and structure, whereas bypassing the late
vital layer 53 primarily affects sharpness, local detail, and appearance
fidelity. In contrast, non-vital layers 12 and 37 produce only minor
deviations. These results suggest that layer sensitivity varies not only
in magnitude but also in the type of visual information affected across
depth.

\begin{table}[t]
\centering
\setlength{\tabcolsep}{1.0mm}
\begin{tabular}{lcccc}
\toprule
\textbf{Task}
& \textbf{DINOv2} $\uparrow$
& \textbf{SSIM} $\uparrow$
& \textbf{LPIPS} $\downarrow$
& \textbf{H-Score} $\uparrow$ \\
\midrule
Add
& 0.87 / \textbf{0.89}
& 0.77 / \textbf{0.82}
& 0.30 / \textbf{0.24}
& 0.47 / \textbf{0.49} \\
Attr.
& 0.94 / \textbf{0.95}
& 0.89 / \textbf{0.92}
& 0.13 / \textbf{0.11}
& 0.54 / \textbf{0.55} \\
Bg.
& 0.93 / \textbf{0.95}
& 0.88 / \textbf{0.91}
& 0.11 / \textbf{0.09}
& 0.44 / \textbf{0.46} \\
Struct.
& 0.86 / \textbf{0.89}
& 0.80 / \textbf{0.85}
& 0.30 / \textbf{0.26}
& 0.46 / \textbf{0.49} \\
Style
& 0.88 / \textbf{0.91}
& 0.82 / \textbf{0.88}
& 0.31 / \textbf{0.26}
& 0.48 / \textbf{0.49} \\
\bottomrule
\end{tabular}
\caption{
Comparison of static and task-specific layer selection.
Each cell reports \textit{Static} / \textit{Task-Specific (Ours)}.
}
\label{table:static_vs_ours}
\end{table}

\subsubsection{Comparison with Static Layer Selection}
We compare our task-specific layer sets with a \textit{Static}
configuration that applies the same universal vital-layer set across
all editing categories~\cite{avrahami2025stable}. Full-layer intervention
largely collapses toward source reconstruction, yielding a low edit
magnitude of $\Delta\mathrm{IMG}=0.055$ (mean per-pixel RGB $L_2$
distance), and is therefore excluded from the active-editing comparison.
As shown in Table~\ref{table:static_vs_ours}, Task-Specific achieves
better DINOv2, SSIM, and LPIPS scores across all five categories,
indicating improved preservation of semantic identity, structural
consistency, and perceptual content. We additionally report H-Score,
the harmonic mean of DINOv2 similarity and CLIP text--image
alignment (CLIP$_{\mathrm{T}}$)~\cite{radford2021clip}, which penalizes
solutions that favor preservation or editability at the expense of the
other. Overall, Task-Specific provides a stronger
preservation--editability balance than task-agnostic static layer
selection.

\subsection{Time Axis: Latent Anchoring}
\label{subsec:time_analysis}
\begin{figure}[t]
    \centering
    \includegraphics[width=0.80\columnwidth]
    {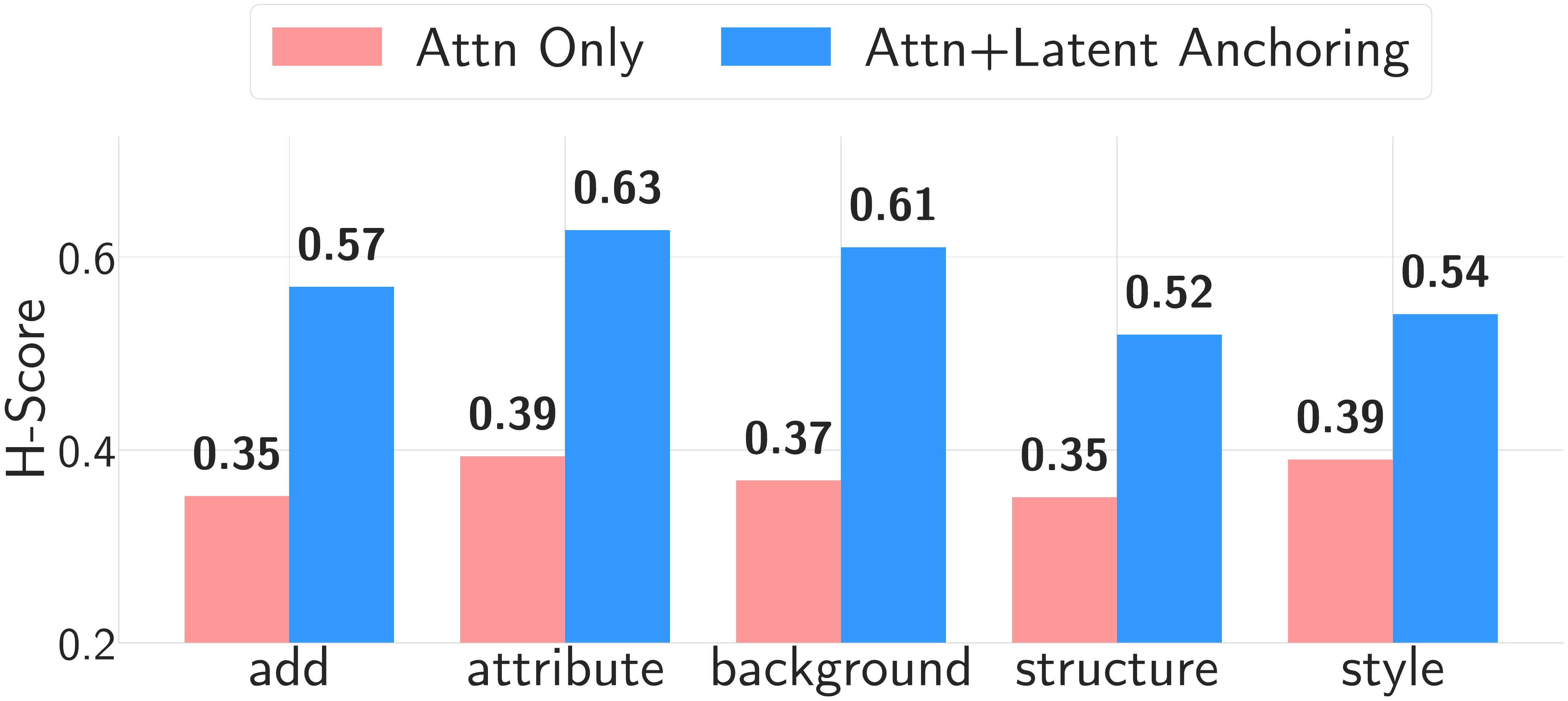}
\caption{
Task-wise H-Score of SA control with and without Latent Anchoring, showing consistent gains across all tasks.
}
    \label{fig:attn_hybrid}
\end{figure}

While self-attention (SA) control~\cite{avrahami2025stable,cao2023masactrl}
preserves structural correspondence and high-level appearance, it does
not fully retain fine-grained identity and details, which benefit from additional trajectory-level control~\cite{avrahami2024diffuhaul}.
We therefore introduce \textit{Latent Anchoring}, which blends the
target latent with the inversion-derived source trajectory over a
task-specific temporal interval~\cite{lipman2022flow,wang2024taming}, directly anchoring the evolving latent state to the source trajectory.
As shown in Figure~\ref{fig:attn_hybrid}, Latent Anchoring consistently
improves H-Score across all five categories. The gains are primarily
driven by improvements in DINOv2 source similarity ($+0.149$ to
$+0.260$), while CLIP$_{\mathrm{T}}$ is largely maintained, varying by
only $-0.030$ to $+0.002$, yielding a more favorable
preservation--editability balance.

\begin{figure}[t]
    \centering
    \includegraphics[width=\columnwidth]
    {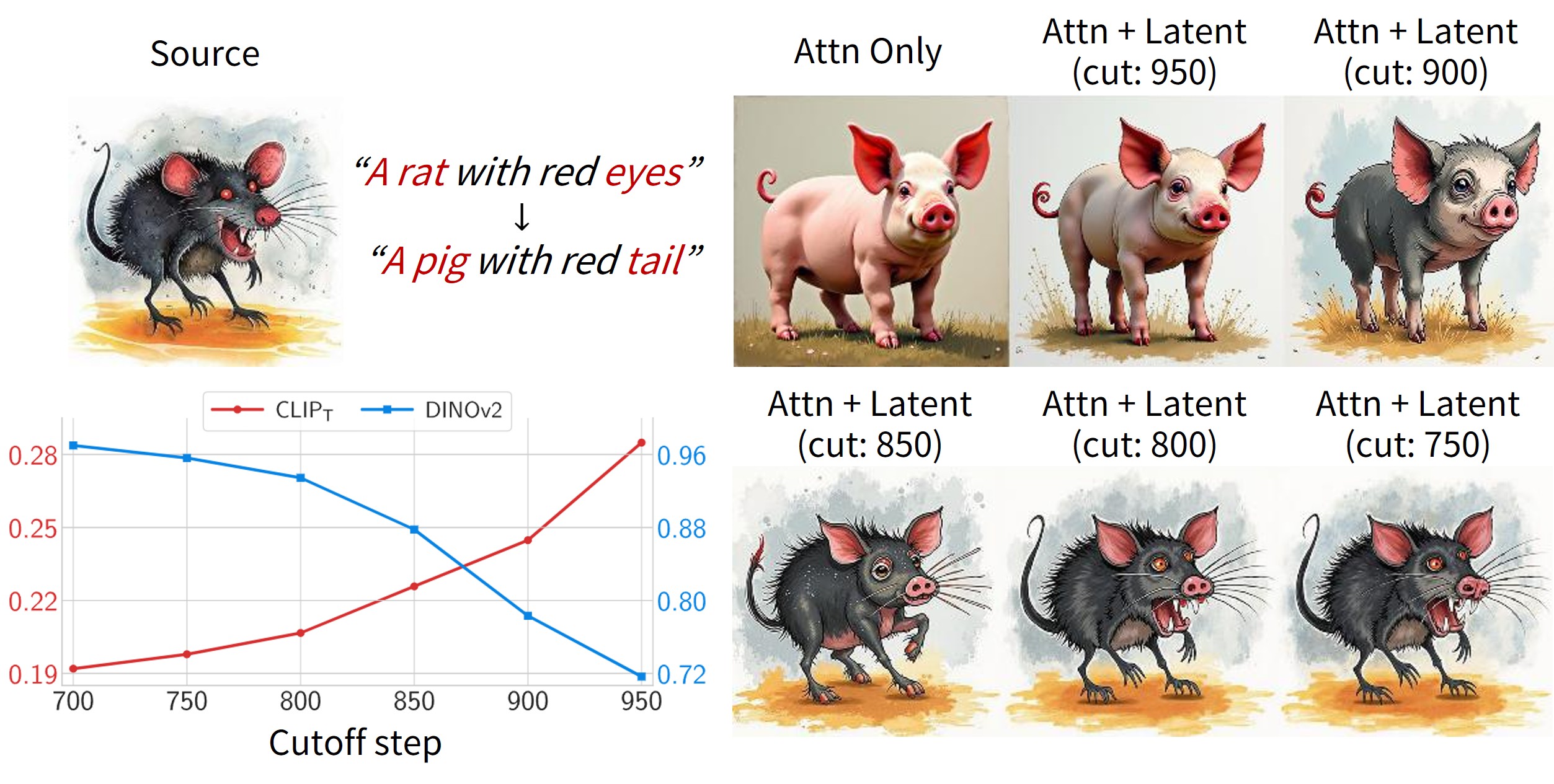}
    \caption{
    Quantitative and qualitative effects of Latent Anchoring duration
    on a representative \textit{Structure} edit.
    }
     \label{fig:time_crossover}
\end{figure}

\begin{figure*}[t]
    \centering
    \includegraphics[width=0.90\textwidth]{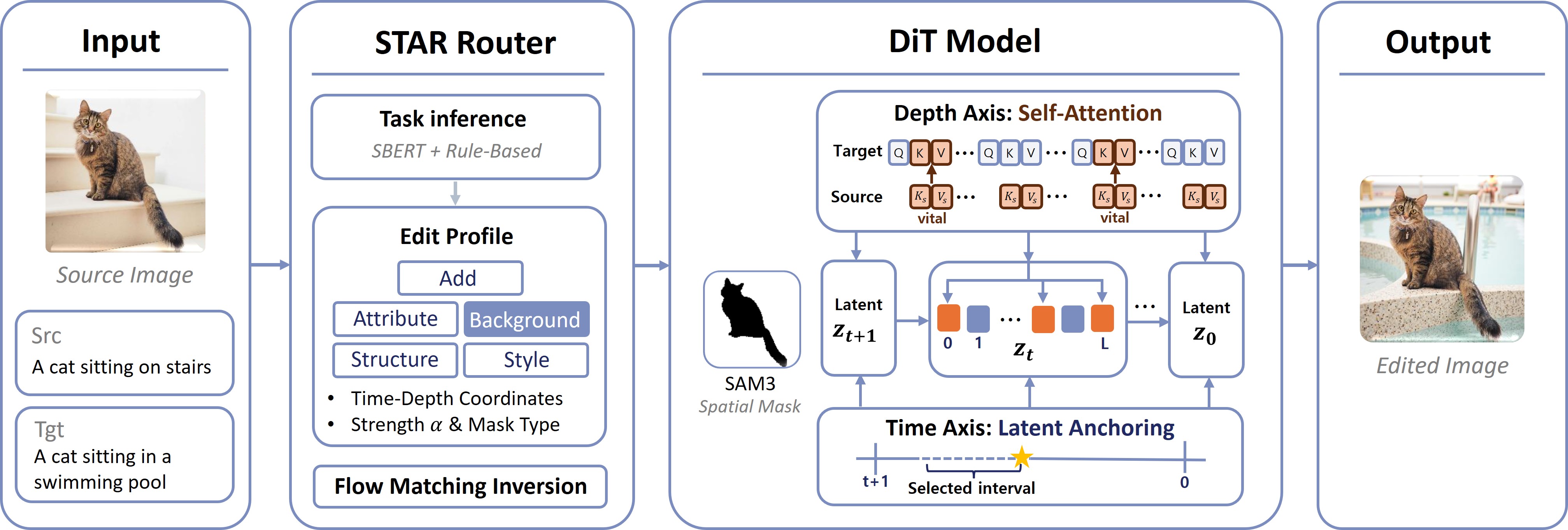}
    \caption{Architecture of the Semantic Task-Adaptive Router (STAR).}
    \label{fig:framework}
\end{figure*}

Latent Anchoring is nevertheless sensitive to its temporal duration.
Prolonged anchoring over-conditions the generation on the source image,
sacrificing editability, whereas premature termination permits identity
drift. We sweep the anchoring cutoff from $t=700$ to $t=950$
in intervals of 50, mapped to the standard 1000-step scale over 50
inference steps. Since denoising proceeds
from high to low timesteps, a higher cutoff corresponds to a shorter
anchoring duration.

As shown by the crossover plot in Figure~\ref{fig:time_crossover},
anchoring duration has opposing effects on editability and preservation:
shorter anchoring increases CLIP$_{\mathrm{T}}$ but reduces DINOv2
similarity, while longer anchoring exhibits the opposite trend.
Their intersection provides an intuitive view of this trade-off,
which we quantify using the H-Score over normalized editability and
preservation to select a task-specific cutoff. Qualitatively, attention-only control and very short anchoring more
strongly introduce the pig-like structure and red tail but weaken source
preservation, whereas longer anchoring better retains the source
composition and appearance while suppressing the requested transformation.

Across tasks, the sweep reveals two distinct temporal regimes rather than
a single universal cutoff. \noindent\textbf{Short Anchoring:} \textit{Structure}
and \textit{Background} favor the higher-cutoff region around
$t=850$--$900$, allowing greater freedom for geometric or scene-level
changes. \noindent\textbf{Extended Anchoring:} \textit{Add}, \textit{Attribute}, and \textit{Style} favor the
lower-cutoff region around $t=750$--$800$, where stronger anchoring
better retains unaffected content and source composition while allowing
the requested change.

These temporal settings capture
category-level preferences rather than per-example optima. To account for this, STAR handles within-category variation by further modulating the anchoring strength with a dynamic $\alpha$, as detailed in the method. Together with the depth analysis, these findings motivate STAR's joint adaptation of transformer Depth and denoising Time.

\section{Method}
\label{method}
Guided by the task taxonomy and Depth--Time analysis in
Section~\ref{sec:analysis}, we introduce the \textbf{Semantic
Task-Adaptive Router (STAR)}, a unified training-free framework that
translates semantic editing intent into an intervention
profile and executes it through coordinated Depth--Time control
(Figure~\ref{fig:framework}). Rather than applying a universal intervention rule, STAR separates
adaptation into two levels: a category-level profile determines
\textit{where} and \textit{when} to intervene, while an
example-dependent strength modulates the target--source balance.
This design turns the task-dependent operating points identified in
Section~\ref{sec:analysis} into an inference-time policy,
combining discrete task-level routing with continuous example-level
modulation without fine-tuning or per-example optimization.

\subsection{Task-Adaptive Edit Profiling}
\label{subsec:star}
Given a source prompt $p_{\mathrm{src}}$ and target instruction
$p_{\mathrm{tgt}}$, STAR identifies one of the five editing categories
and retrieves the corresponding profile derived in
Section~\ref{sec:analysis}. Each profile specifies task-specific vital
layers $V_c$, temporal setting $\tau_c$, and mask policy $m_c$:
\begin{equation}
    \Pi_c = (V_c,\,\tau_c,\,m_c).
    \label{eq:edit_profile}
\end{equation}
Thus, STAR coordinates the Depth and Time interventions through a
task-specific profile rather than treating them independently.

The category can be specified manually or inferred using
lightweight lexical rules and a linear classifier over frozen
Sentence-BERT (SBERT) embeddings~\cite{reimers2019sbert}. While $\Pi_c$ captures task-level differences, requests within the same
category may require different editing strengths. STAR therefore measures the
semantic displacement between the source and target prompts as
\begin{equation}
d =
\left\|
\mathcal{E}(p_{\mathrm{tgt}})
-
\mathcal{E}(p_{\mathrm{src}})
\right\|_2,
\qquad
\alpha = \mathrm{clip}(d),
\label{eq:dynamic_alpha}
\end{equation}
where $\mathcal{E}$ denotes the frozen SBERT encoder. The task-specific profile $\Pi_c$ determines the task-level intervention coordinates,
while $\alpha$ continuously modulates the target--source latent balance
for each example. In a controlled ablation, dynamic $\alpha$ improves H-Score by
$+0.025$ over a fixed-strength baseline, supporting
example-specific strength modulation.

\subsection{Profile-Guided Dual-Axis Editing}
\label{subsec:dual_axis}
Given the routed profile, STAR executes complementary interventions
along transformer Depth and denoising Time. We apply
Flow-Matching Inversion~\cite{lipman2022flow,wang2024taming} to the
source image to obtain a source-aligned latent trajectory
$\{z_t^{\mathrm{src}}\}$. For spatially localized categories, the profile's mask
policy is instantiated with SAM3~\cite{carion2025sam3},
using object masks for \textit{Attribute} and inverted masks for
\textit{Background} edits.
\noindent\textbf{Time Axis: Latent Anchoring.}
Within the routed temporal interval, STAR applies
\begin{equation}
z_t^{\mathrm{out}}
=
M\odot
\left(
\alpha z_t+(1-\alpha)z_t^{\mathrm{src}}
\right)
+
(1-M)\odot z_t^{\mathrm{src}},
\label{eq:latent_anchor}
\end{equation}
where $M$ is the editable-region mask and is set to all ones when
spatial localization is not used. The temporal profile controls the anchoring duration, while $\alpha$
controls the target--source blending ratio within that interval.
\noindent\textbf{Depth Axis: Self-Attention Control.}
At the routed vital layers $\ell\in V_c$, STAR replaces the target
branch's self-attention keys and values with those from the source
branch while retaining the target queries. All remaining transformer
blocks are left unconstrained. This selective control preserves
task-relevant source structure without uniformly restricting the full
network.

Together, the routed Depth and Time controls operationalize each
semantic edit profile as a unified intervention policy rather than a
fixed layer set or denoising schedule. Further implementation details are in the Supplementary Material.

\begin{figure*}[t]
\centering
\includegraphics[width=\textwidth]{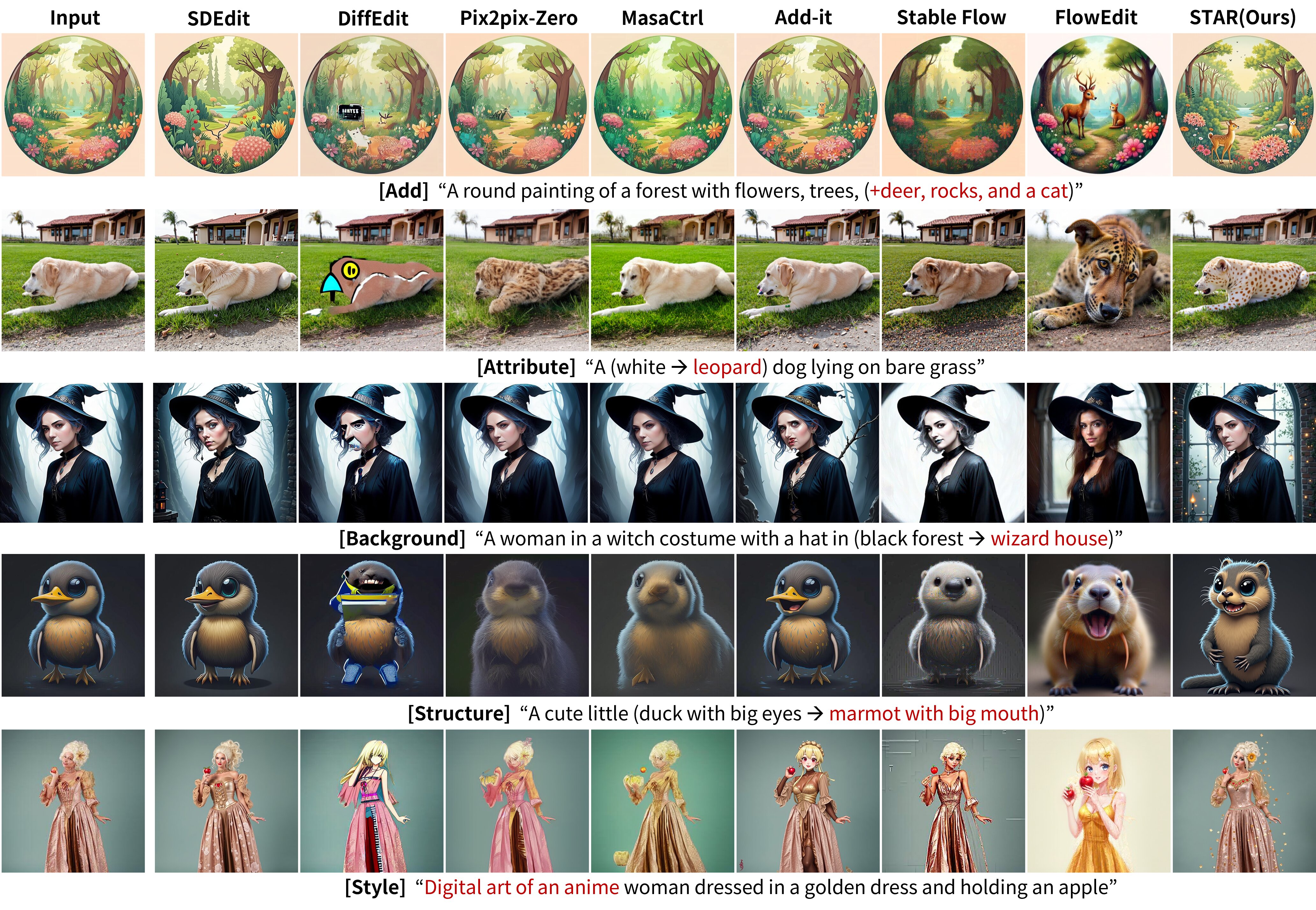}
\caption{Qualitative comparison on PIE-Bench across five editing tasks. STAR executes precise edits with high fidelity, while other models often suffer from under-editing or over-editing.}
\label{fig:qualitative_comparison}
\end{figure*}

\begin{table*}[t]
\centering
\small
\setlength{\tabcolsep}{0.8mm}
\begin{tabular}{lcccccc|cccc}
\toprule
& \multicolumn{6}{c}{\textbf{PIE-Bench}}
& \multicolumn{4}{c}{\textbf{EditVal}} \\
\cmidrule(lr){2-7}
\cmidrule(lr){8-11}
\textbf{Method}
& \textbf{H-Score} $\uparrow$
& \textbf{CLIP$_{\mathrm{T}}$} $\uparrow$
& \textbf{DINOv2} $\uparrow$
& \textbf{PSNR} $\uparrow$
& \textbf{DreamSim} $\uparrow$
& \textbf{Avg. Rank} $\downarrow$
& \textbf{H-Score} $\uparrow$
& \textbf{PSNR} $\uparrow$
& \textbf{DreamSim} $\uparrow$
& \textbf{Avg. Rank} $\downarrow$ \\
\midrule

Add-it
& \underline{0.58}
& 0.24
& 0.94
& \underline{21.97}
& \textbf{0.91}
& \underline{2.80}
& 0.50
& 20.39
& 0.87
& 4.0 \\

DiffEdit
& 0.43
& 0.22
& 0.91
& 20.74
& 0.84
& 8.00
& 0.46
& \underline{22.03}
& 0.87
& 5.6 \\

FlowEdit
& 0.51
& \textbf{0.28}
& 0.83
& 12.29
& 0.75
& 6.40
& 0.44
& 11.63
& 0.67
& 6.4 \\

MasaCtrl
& 0.58
& 0.25
& 0.92
& 18.16
& 0.88
& 3.00
& \underline{0.54}
& 17.12
& 0.80
& \underline{2.4} \\

Pix2Pix-Zero
& 0.54
& 0.23
& 0.91
& 20.86
& 0.85
& 4.40
& 0.52
& 20.20
& 0.79
& 3.2 \\

SDEdit
& 0.56
& 0.23
& \underline{0.95}
& 20.55
& 0.90
& 3.80
& 0.46
& 19.41
& \underline{0.88}
& 5.4 \\

Stable Flow
& 0.51
& 0.24
& 0.90
& 17.83
& 0.88
& 6.20
& 0.43
& 14.96
& 0.82
& 6.8 \\

\textbf{STAR (Ours)}
& \textbf{0.62}
& \underline{0.25}
& \textbf{0.96}
& \textbf{24.96}
& \underline{0.91}
& \textbf{1.40}
& \textbf{0.55}
& \textbf{23.74}
& \textbf{0.88}
& \textbf{2.2} \\

\bottomrule
\end{tabular}
\caption{
Quantitative comparison on PIE-Bench and EditVal.
Best and second-best results are shown in bold and underlined,
respectively; rankings use unrounded values.
}
\label{tab:main_quant}
\end{table*}

\section{Experiments}
\label{experiment}

\subsection{Experimental Setup}
We evaluate STAR on PIE-Bench~\cite{ju2024pie} and EditVal~\cite{basu2023editval}.
PIE-Bench serves as our primary benchmark, using 400 editing pairs
balanced across our five-task taxonomy, while EditVal provides 250 additional editing
pairs with more natural-image-oriented cases. We map the original edit
types of both benchmarks into our taxonomy and evaluate all methods
on identical subsets.
We compare against a diverse set of training-free editors, spanning
established baselines, task-specialized methods, and recent
state-of-the-art approaches: SDEdit~\cite{meng2021sdedit},
DiffEdit~\cite{couairon2022diffedit},
Pix2Pix-Zero~\cite{parmar2023zero},
MasaCtrl~\cite{cao2023masactrl},
Add-it~\cite{tewel2025add},
FlowEdit~\cite{kulikov2025flowedit}, and
Stable Flow~\cite{avrahami2025stable}. This diverse comparison covers
both specialized editors designed for particular edit types and unified
methods intended to handle more general editing requests.
Where applicable, we use a common FLUX.1-dev
backbone~\cite{flux2024}; methods tied to Stable Diffusion retain their
native backbone.

\subsection{Results}

\subsubsection{Qualitative Comparison}
Figure~\ref{fig:qualitative_comparison} compares STAR with representative
baselines across the five editing categories. Competing methods often
exhibit asymmetric behavior: conservative methods such as
SDEdit~\cite{meng2021sdedit} and MasaCtrl~\cite{cao2023masactrl}
may under-realize the requested edit, whereas stronger methods
such as FlowEdit~\cite{kulikov2025flowedit} can alter source identity
or unrelated content. In contrast, STAR adapts its Time--Depth profile
to the editing intent, producing the requested semantic change while
retaining task-relevant source content. Additional qualitative
comparisons are provided in the Supplementary Material.

\subsubsection{Quantitative Comparison}
We report CLIP$_{\mathrm{T}}$ for target-prompt alignment, DINOv2 for
source-content preservation, PSNR~\cite{hore2010psnr} for pixel-level
fidelity, and $1-$DreamSim~\cite{fu2023dreamsim} for human-aligned
perceptual similarity. H-Score measures preservation--editability
balance as the harmonic mean of normalized CLIP$_{\mathrm{T}}$ and
DINOv2, while Avg. Rank averages task-wise H-Score ranks across the
five categories (lower is better).
Table~\ref{tab:main_quant} summarizes results on PIE-Bench and EditVal.
On PIE-Bench, STAR achieves the best H-Score, DINOv2, PSNR, and
Avg. Rank, and the second-best CLIP$_{\mathrm{T}}$ and DreamSim.
FlowEdit attains the highest CLIP$_{\mathrm{T}}$ but the lowest DINOv2,
highlighting the editability--preservation trade-off that STAR better
balances. On EditVal, STAR again achieves the best H-Score, PSNR,
DreamSim, and Avg. Rank, supporting generalization beyond PIE-Bench. Its top Avg. Rank on both benchmarks further
shows that these gains are consistent across editing tasks rather than
concentrated in a few categories.

\begin{table}[t]
\centering
\small
\setlength{\tabcolsep}{4pt}
\begin{tabular}{lccccc}
\toprule
\textbf{Criterion}
& \textbf{Add}
& \textbf{Attr.}
& \textbf{Bg.}
& \textbf{Struct.}
& \textbf{Style} \\
\midrule
Editability
& 87.30 & 85.71 & 85.71 & 90.48 & 85.71 \\
Preservation
& 80.95 & 76.19 & 68.25 & 63.49 & 57.14 \\
Balance
& 84.13 & 85.71 & 84.13 & 82.54 & 77.78 \\
\bottomrule
\end{tabular}
\caption{
Task-wise user-study win rates (\%) of STAR against competing methods
on PIE-Bench. Higher values indicate more frequent preference for STAR.
}
\label{tab:user_study_taskwise}
\end{table}

\subsubsection{User Study}
We conduct a blind A/B user study with 60 participants over
45 PIE-Bench editing pairs, covering all five task categories.
Participants compare STAR with competing methods according to
(1) \textit{Editability}, measuring adherence to the requested edit;
(2) \textit{Preservation}, measuring fidelity to the source and
unintended regions; and (3) \textit{Balance}, measuring the overall
trade-off between the two.
As shown in Table~\ref{tab:user_study_taskwise},
STAR is preferred across all tasks and criteria, with balance win rates
above $77\%$ for every category, corroborating the quantitative
preservation--editability advantage.

\subsubsection{Plug-and-Play Extensibility}
\begin{figure}[t]
\centering
\includegraphics[width=\columnwidth]{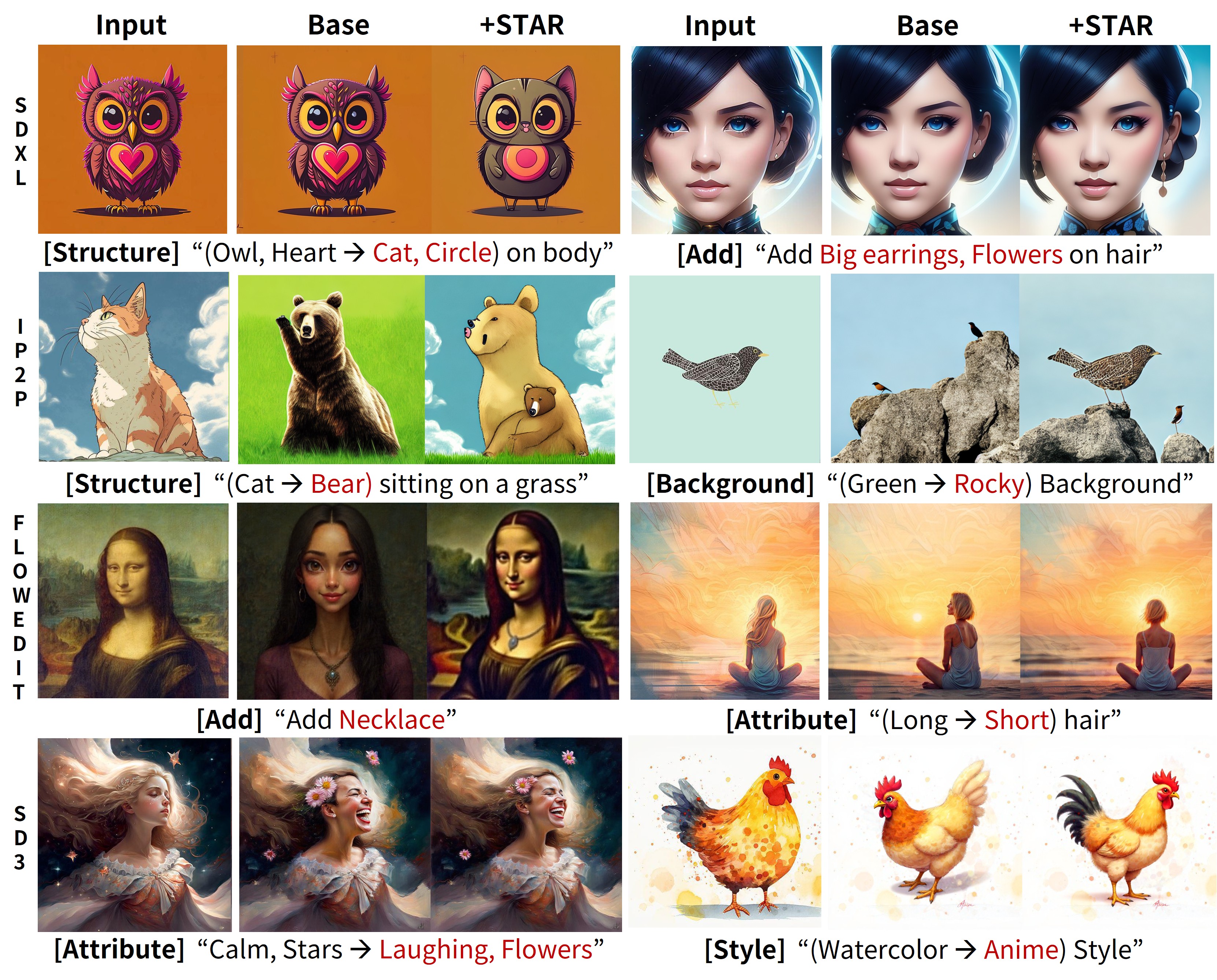}
\caption{Plug-and-play qualitative results.
Across U-Net- and DiT-based editing pipelines, STAR improves editability
while better preserving task-relevant source content.
}
\label{fig:plug_and_play}
\end{figure}

To test whether STAR is tied to its default FLUX backbone, we integrate
it into four representative U-Net- and DiT-based editing pipelines on
the same 200-example PIE-Bench subset. For U-Net backbones, STAR maps its Depth axis to U-Net block groups
based on an SDXL vitality analysis while preserving its task-specific
temporal routing. STAR consistently improves H-Score for FlowEdit ($+0.026$), InstructPix2Pix (IP2P) ($+0.029$), SDXL ($+0.025$), and SD3 ($+0.013$) across diverse editing mechanisms.
Figure~\ref{fig:plug_and_play} shows that these gains are also visually
apparent: adding STAR corrects under-editing in conservative outputs
while reducing over-editing and source drift in more aggressive ones
across diverse edit types. Together, these results support STAR as a transferable control strategy across heterogeneous editing architectures.

\subsubsection{Multi-Intent Extension}
Although STAR is designed primarily for single-intent editing, its
task-specific profiles can be composed at inference time without
retraining. We evaluate this extensibility on 100 two-intent examples covering all ten pairwise combinations of our five categories, comparing sequential two-stage editing with a one-pass union of the corresponding profiles. The union strategy improves the two intent-wise H-Scores from
$0.39/0.42$ to $0.54/0.60$ and raises the all-intent success rate from
$16\%$ to $44\%$. Combinations with less
competing structural demands, such as \textit{Add+Attribute} and
\textit{Attribute+Style}, compose particularly well, while pairs
requiring concurrent structural transformation remain more challenging.
These results suggest that STAR's task-specific control profiles can
extend compositionally beyond the single-intent setting.

Additional task-wise metrics, user-study details, plug-and-play results,
and multi-intent analyses are provided in the Supplementary Material.

\subsubsection{Limitations \& Future Work}
STAR currently operates with a compact five-task taxonomy and
category-level control profiles, which may not fully capture highly ambiguous or compound
instructions. While our multi-intent results show that simple profile
composition can extend this setting, complex structural combinations
remain challenging. As is common in
training-free editing, performance may also degrade in unconstrained
scenes with severe occlusion or complex
visual content. Future work
will explore richer intent representations, more flexible profile
composition, and improved robustness in challenging real-world settings.

\section{Conclusion}
We address the fundamental trade-off between editability and preservation in training-free editing by replacing single static interventions with task-adaptive control. Our analysis of DiT architectures along the dual axes of transformer Depth
and denoising Time identifies task-specific optimal Time--Depth intervention
profiles. Conditioned on user intent, STAR selects
the appropriate task profile and control strength, applying interventions
at the corresponding coordinates. This adaptive strategy achieves a stronger preservation--editability balance than
recent state-of-the-art baselines, while providing a unified,
training-free, and plug-and-play framework applicable across diverse
editing tasks and architectures.

\section*{Acknowledgments}
This work was supported in part by a Korea Internet \& Security Agency (KISA) grant funded by the Korean government (PIPC) (No. RS-2026-25530348, Development of Evaluation Technologies for the Safety and Utility of Unstructured Synthetic Data), a National IT Industry Promotion Agency (NIPA) grant funded by the Korean government (MSIT) (No. RS-2026-25621569, Research and Development of SDF-Specialized Physical AI Foundation Models for Heterogeneous Device Collaboration), and an Institute of Information \& communications Technology Planning \& Evaluation (IITP) grant funded by the Korean government (MSIT) (No. RS-2024-00459618, Research on improving intelligent command and control capabilities based on generative AI and real-time 3D digital twin construction).

\bibliography{aaai2027}


\end{document}